\pdfoutput=1
\documentclass[conference]{IEEEtran}
\usepackage{times}
\usepackage{amsmath,amssymb}
\usepackage{graphicx}
\usepackage{booktabs}
\usepackage[numbers]{natbib}
\usepackage{xcolor}
\definecolor{linkteal}{HTML}{145C73}
\usepackage[bookmarks=true,colorlinks=true,linkcolor=linkteal,citecolor=linkteal,urlcolor=linkteal]{hyperref}
\makeatletter
\newcommand{\captionof}[2]{\def\@captype{#1}\caption{#2}}
\makeatother
\begin{document}
\title{Emelia: An Exploration--Mastery--Distillation Loop for Generalizable Humanoid Locomanipulation}
\author{Tongye Xu, Yumeng Liu, Yijun Fan, Jian Deng,\\
Haojian Lu, Yiyi Liao, Rong Xiong, and Yue Wang\\[4pt]
Zhejiang University\\[2pt]
\url{https://nangongyeee.github.io/Emelia/}}
\IEEEoverridecommandlockouts
\IEEEaftertitletext{
\begin{minipage}{\textwidth}
\centering
\includegraphics[width=\linewidth]{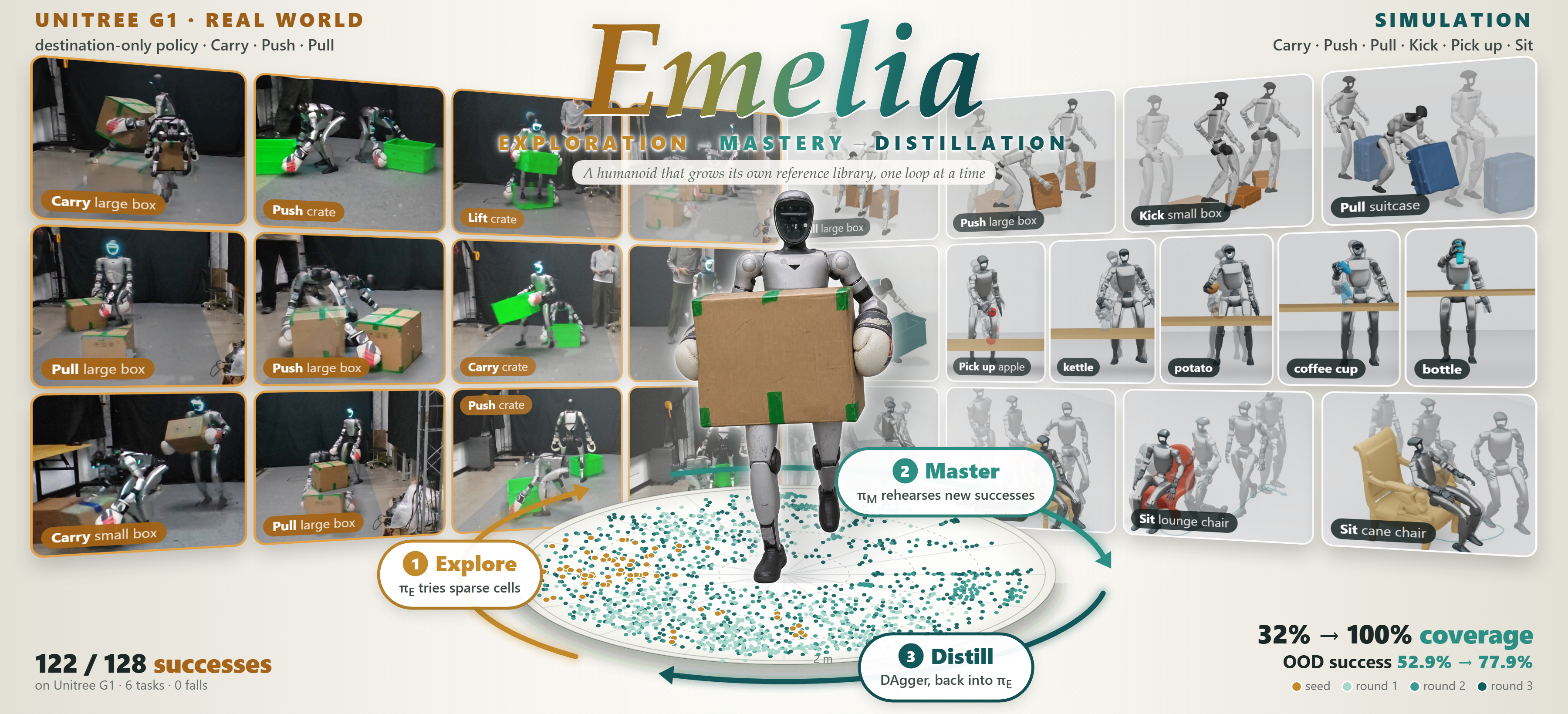}
\par
\begingroup
\makeatletter\def\@captype{figure}\makeatother
\caption{\textbf{Emelia.} An exploration--mastery--distillation loop jointly expands a robot-executable reference library (32\%$\to$100\% coverage, 52.9\%$\to$77.9\% OOD) and destination-only control, transferring to Unitree G1 (left, 122/128, zero falls) and previewed simulated skills (right; center robot illustrative).}
\label{fig:teaser}
\endgroup
\end{minipage}\par\medskip
}
\maketitle
\begin{abstract}
Humanoid locomanipulation controllers act largely as reference trackers, so
their capability is bounded by their reference library. Yet references from
teleoperation, mocap, or generative models are costly, require retargeting, and
may fail on the robot. We present Emelia, a self-improving loop that builds a
destination-only policy and its robot-executable reference library jointly. Each
round, an exploration policy attempts sparse targets, and executions passing
outcome and process checks join the library. A mastery policy then rehearses
these references in closed loop, and DAgger distills that feedback mastery back
into the explorer. Unlike outcome-only filtering, tightened process checks
prevent gait degradation and preserve cross-simulator transfer, while a
diffusion world--action explorer accelerates OOD discovery. From 651
demonstrations, three rounds expand coverage from 32\% to 100\% and raise OOD
success from 52.9\% to 77.9\%. On a Unitree G1, a policy distilled from the
expanded library succeeds in 122/128 trials across six tasks with zero falls.
Project page: \url{https://nangongyeee.github.io/Emelia/}.
\end{abstract}
\section{Introduction}\label{sec:introduction}
Humanoid locomanipulation requires moving or pushing objects to commanded
destinations while coordinating whole-body balance, gait, and contact. Because
task completion is a sparse arrival event, learning such skills from scratch
with RL is notoriously hard. Existing controllers therefore act as reference
trackers bounded by their reference library, leaving uncovered directions
unreliable.

The bottleneck lies in the scarcity and cost of reference data. Teleoperation
yields robot-executable clips, but operators must manage balance and each clip
serves one target. Motion capture requires a performer and physical setup per
clip, whereas generative models produce lower-quality motions. Both also
require retargeting, which introduces error and cannot guarantee executability.
The central question is how to cheaply obtain natural, robot-executable
references covering the target space.

Alternatively, the policy itself can generate new data: even when trained on a
sparse library, a destination-only controller occasionally succeeds on unseen
goals. A natural idea is to directly imitate these successful rollouts. However,
a single rollout provides no corrective actions once the robot drifts off-path,
so direct imitation yields little improvement. Learning closed-loop recovery
calls for RL---and while end-to-end RL struggles to discover long-horizon
interactions from scratch, tracking RL excels once a feasible trajectory is
given. Our key insight is therefore to treat each rare success not as actions to
copy, but as a new \emph{reference motion}: master it in closed loop, distill
that mastery back into the explorer, and repeat, growing the policy and the
reference library jointly.

We present Emelia, a trajectory-level exploration--mastery--distillation loop
(Fig.~\ref{fig:teaser}). Each round, a destination-only explorer attempts
sparse regions, and rollouts passing arrival and quality checks join the
library. A mastery policy rehearses them in closed loop with RL, and DAgger
distills this mastery back into the explorer. Sustaining high-quality growth
raises two challenges. First, all three loop stages must succeed together
without stalling or forgetting. Second, checking arrival alone amplifies
degenerate gaits such as shuffling. We prevent this with progressively
tightened process checks, requiring no learned value function. Finally, data
efficiency hinges on OOD generalization of the reference-free explorer, which
we accelerate with a diffusion world--action model (WAM) using auxiliary
future-state prediction (Sec.~\ref{sec:method-impl}). We contribute:
\begin{itemize}
\item \textbf{Emelia loop:} Jointly grows a destination-only policy and library
via exploration, mastery, and distillation.
\item \textbf{Positive-growth conditions:} Characterize expansion vs.\ stalling
and show process checks prevent gait collapse.
\item \textbf{WAM explorer:} Auxiliary future-state prediction boosts OOD
generalization and accelerates qualified exploration.
\item \textbf{Validation \& open library:} Validated on omnidirectional
locomanipulation in simulation and zero-shot sim-to-real on Unitree G1; library
released upon acceptance.
\end{itemize}

\section{Related Work}\label{sec:related}
Reference tracking~\citep{peng2018deepmimic} underpins whole-body humanoid
control~\citep{chen2025gmt,luo2025sonic,liao2025beyondmimic,he2025asap} and
human--object interaction~\citep{xu2025intermimic}. Traditional
locomanipulation pipelines decouple high-level task, contact, or subgoal
planning from low-level
tracking~\citep{xie2023boxplanning,ciebielski2025tamp,cao2026hiwet}, easing
long-horizon search at the cost of explicit interfaces and handoffs. Unified
goal-conditioned policies instead map sparse targets directly to actions via
task rewards~\citep{dao2024box,hu2026vofa}, reference
distillation~\citep{tessler2025maskedmanipulator,he2026ultra}, or hybrid
imitation--RL~\citep{wang2026references}, yet remain bounded by reference
libraries from teleoperation~\citep{ben2025homie,he2024omnih2o}, retargeted
mocap~\citep{yang2026omniretarget,singh2026expert}, or generative
models~\citep{li2023omomo,xie2026grail}. Emelia instead expands the library
with the robot's own closed-loop rollouts, ensuring executability by
construction.

Offline generators adapt seeds via splicing, planning, or trajectory
optimization~\citep{mandlekar2023mimicgen,lin2026humanoidmimicgen,hwang2026dcrr,yang2025physicsgen,taouil2026motiondisco}
outside the goal policy. Conversely, HER~\citep{andrychowicz2017her},
GCSL~\citep{ghosh2021gcsl}, self-imitation~\citep{oh2018sil}, and
Go-Explore~\citep{ecoffet2021return} reuse policy rollouts or states, but
logged open-loop actions lack corrective labels under drift. Emelia combines
explorer generalization with outcome/process checks, closed-loop tracking RL,
and DAgger~\citep{ross2011dagger} on explorer-visited states.

\begin{figure}[t]
\centering
\includegraphics[width=0.95\linewidth]{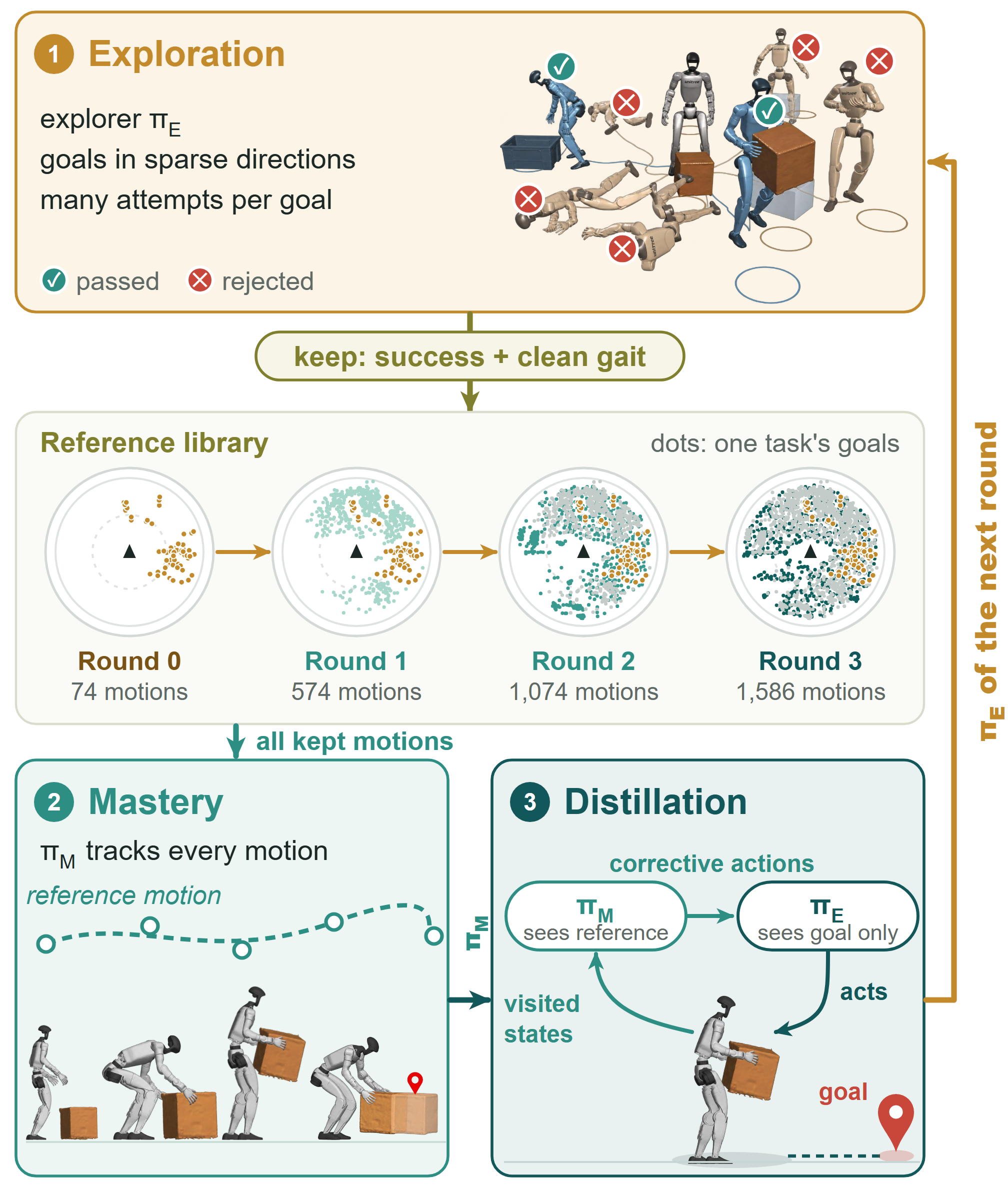}
\caption{The Emelia loop. $\pi_E^k(a\mid o_E)$ explores sparse targets;
rollouts passing $S, Q_{k+1}$ enter $\mathcal{B}_{k+1}$ (crate push,
74$\to$1,586, Rounds 0--3). $\pi_M^{k+1}$ rehearses $\mathcal{B}_{k+1}$ with
PPO, and DAgger distills it into $\pi_E^{k+1}$.}
\label{fig:method}
\end{figure}

Diffusion models capture multimodal
actions~\citep{chi2023diffusion,huang2025diffuseloco}, state--action
plans~\citep{janner2022diffuser,huang2026diffusionmpc}, or latent plans with
inverse dynamics~\citep{xie2025ldp}. Predictive-action diffusion couples
actions and future states under DAgger via branched expert-takeover
rollouts~\citep{ye2026predactor}. Our WAM instead decouples both targets in one
uninterrupted rollout ($\pi_M$ labels actions while the simulator supplies
future states) and drops the state head at execution.

\section{Method}\label{sec:method}

\subsection{Exploration--Mastery--Distillation Loop}\label{sec:method-loop}

\textbf{Problem formulation.}
A task specifies an object, a 3D destination $g\in\mathbb{R}^3$ for the object
center, and an interaction type $\kappa\in\{\text{carry},\text{push},\text{pull}\}$. An
execution $\tau$ passes the \emph{outcome check}, $S(\tau,g)=1$, if the object
center reaches within 20\,cm of $g$ in 3D without falling. Emelia maintains two
multi-task policies: a destination-only explorer $\pi_E(a\mid o_E)$ mapping
observations $o_E$ (proprioceptive history, object pose/dimensions, relative
goal $g$, and $\kappa$) to actions $a$ without a reference, and a mastery
policy $\pi_M(a\mid o_E,m)$ that also observes a phase-aligned robot--object
reference $m$. From a seed library $\mathcal{B}_0$ of 651 retargeted clips from ULTRA's
open-source dataset~\citep{he2026ultra} (and initial $\pi_M^0,\pi_E^0$), each
round $k=0,1,2$ maps $(\pi_E^k,\mathcal{B}_k)$
to $(\pi_E^{k+1},\mathcal{B}_{k+1})$ (Fig.~\ref{fig:method}):
\begin{equation}
\begin{aligned}
\mathcal{T}_k &= \textsc{Explore}(\pi_E^k,\mathcal{B}_k),\\
\mathcal{A}_{k+1} &= \{\tau\in\mathcal{T}_k : S(\tau,g_\tau)=1,\ \tau\in Q_{k+1}\},\\
\mathcal{B}_{k+1} &= \mathcal{B}_k\cup\textsc{Select}(\mathcal{A}_{k+1}),\\
\pi_M^{k+1} &= \textsc{Master}(\mathcal{B}_{k+1}),\\
\pi_E^{k+1} &= \textsc{Distill}(\pi_M^{k+1},\mathcal{B}_{k+1}),
\end{aligned}
\label{eq:loop}
\end{equation}
where $g_\tau$ is the commanded goal, $Q_{k+1}$ denotes round-$(k{+}1)$ process
checks ($Q_1,Q_2,Q_3$), and $\textsc{Select}$ applies per-cell quotas. Every
reference added after $\mathcal{B}_0$ is thus a closed-loop physics execution
by a destination-only policy.

\textbf{Exploration.}
Each task's seed annulus is partitioned into 128 equal-area polar cells
(8 radial $\times$ 16 angular) centered at the initial robot pose, counting
coverage at the \emph{achieved} endpoint. Each round prioritizes sparse
cells~\citep{ecoffet2021return}, compensates undershoot, and runs frozen
stochastic $\pi_E^k$ for $K$ attempts per target under a coverage-then-density
quota (adding up to 8$\to$12 new clips/cell). Since $S(\tau,g)=1$ checks arrival only, we gate
admission with trajectory-level \emph{process checks}
$Q_r=\{\tau : q_i(\tau;\theta_r^i)=1\ \forall i\in\mathcal{I}_r\}$ ($r=1,2,3$)
combining interaction (e.g., object lift $>8$\,cm for carry, lift $<12$\,cm for push, resting end) and gait
checks (e.g., foot lift $>0.8$\,cm, rejecting foot airtime $<0.2$\,s and cumulative slip
$>35$\,cm, among others), tightened across rounds ($\mathcal{I}_1\subseteq\mathcal{I}_2\subseteq\mathcal{I}_3$, Sec.~\ref{sec:exp-checks}).

\textbf{Mastery and distillation.}
Imitating open-loop records fails once execution drifts to an unvisited state.
We instead treat each retained rollout as a kinematic reference $m$ and train
$\pi_M^{k+1}$ on $\mathcal{B}_{k+1}$ with closed-loop PPO, turning rare
successes into feedback-stabilized skills. Freezing $\pi_M^{k+1}$, we continue
training $\pi_E^{k+1}$ from $\pi_E^k$ via online DAgger~\citep{ross2011dagger}:
episodes sample a task and reference with $g$ at its endpoint, while $\pi_E$
acts and $\pi_M^{k+1}$ supplies corrective labels.

\subsection{Conditions for Positive Growth}\label{sec:method-growth}
Let $\Delta\mathcal{B}_k=\mathcal{B}_{k+1}\setminus\mathcal{B}_k$ be newly
admitted references, $\mathcal{U}_k$ the empty cells in $\mathcal{B}_k$, and
$p_k(c\mid g)=\mathbb{P}_{\pi_E^k}[S(\tau,g){=}1\wedge\tau\in Q_{k+1}\wedge\mathrm{end}(\tau)\in c\mid g]$
the per-attempt probability of a qualified rollout landing in cell $c$. Testing
destinations $G_c$ for $K$ independent attempts covers $c$ with probability
\begin{equation}
P_{\text{cell}}(c) = 1 - \prod_{g\in G_c}\bigl(1 - p_k(c\mid g)\bigr)^K.
\label{eq:cell-disc}
\end{equation}
We track the closed-loop mastery rate $M_k$ on $\Delta\mathcal{B}_k$ and
distillation retention $R_k$ on $\mathcal{B}_{k+1}$:
\begin{equation}
M_k = \mathbb{P}_{\pi_M^{k+1}}[S{=}1\!\mid\!\Delta\mathcal{B}_k],
\;\;
R_k = \frac{\mathbb{P}_{\pi_E^{k+1}}[S{=}1\!\mid\!\mathcal{B}_{k+1}]}{\mathbb{P}_{\pi_M^{k+1}}[S{=}1\!\mid\!\mathcal{B}_{k+1}]}.
\label{eq:mr}
\end{equation}
Empirically, sustained growth tracks three conditions:
\begin{enumerate}
\item \textbf{Exploration ($p_k(c\mid g)>0$ on $\mathcal{U}_k$).} Positive
$p_k(c\mid g)$ drives $P_{\text{cell}}(c)\to 1$ as $K$ grows, whereas
$p_k(c\mid g)=0$ across $\mathcal{U}_k$ stalls cell discovery
($\mathcal{U}_{k+1}=\mathcal{U}_k$).
\item \textbf{Mastery ($M_k\approx 1$).} High closed-loop tracking on
$\Delta\mathcal{B}_k$ supplies valid corrective labels. If $M_k\ll 1$ or
mastery is bypassed by direct BC, supervision breaks under drift
(Sec.~\ref{sec:exp-ablation}).
\item \textbf{Distillation ($R_k\approx 1$).} High fixed-capacity retention
transfers $\mathcal{B}_{k+1}$ to $\pi_E^{k+1}$ and lifts $p_{k+1}$ near
$\Delta\mathcal{B}_k$, whereas decaying $R_k$ stalls the loop.
\end{enumerate}
Crucially, (1)--(3) govern expansion \emph{rate}, not \emph{direction}: under
the outcome check $S$ alone, coverage still grows while gait quality
$\mathbb{P}_{\Delta\mathcal{B}_k}[\tau\in Q_{\text{gait}}]$ degrades over
rounds. Enforcing $S\wedge Q_{k+1}$ with
$\mathcal{I}_1\subseteq\mathcal{I}_2\subseteq\mathcal{I}_3$ constrains growth
to natural gaits without a learned value function (Sec.~\ref{sec:exp-checks}).

\subsection{Policy Implementation}\label{sec:method-impl}

\textbf{Mastery policy.}
Following reference-conditioned whole-body
tracking~\citep{peng2018deepmimic,he2026ultra}, a single multi-task
$\pi_M(a\mid o_E,m)$ is trained with PPO~\citep{schulman2017ppo} under dense
imitation rewards on body kinematics, object motion, relative geometry, and
contact consistency, maintaining high $M_k$ across expanding libraries.

\begin{figure}[t]
\centering
\includegraphics[width=0.95\linewidth]{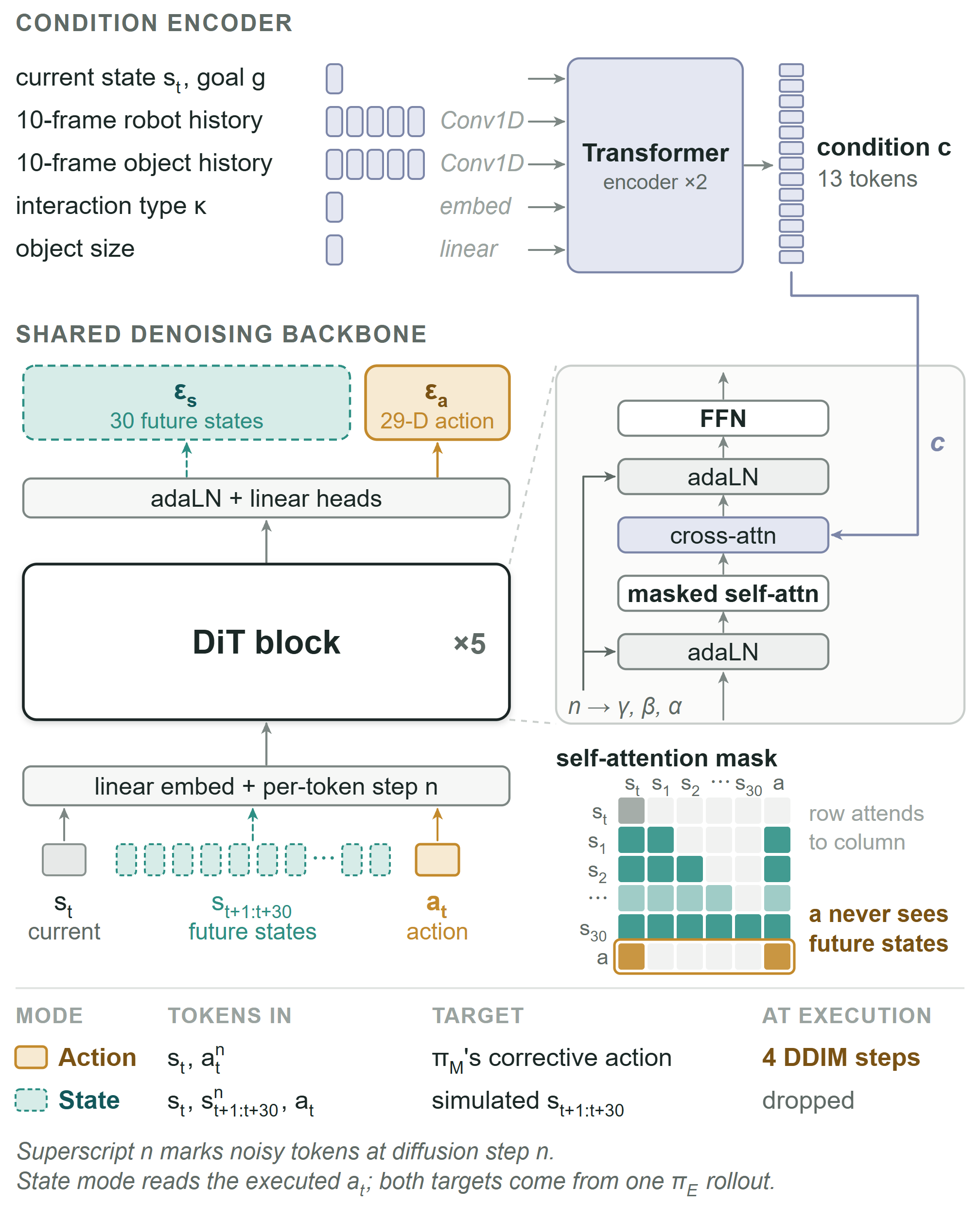}
\caption{Diffusion WAM explorer $\pi_E(a\mid o_E)$. Masked self-attention
blocks action tokens from future-state tokens; the auxiliary 30-frame state
branch (dashed) shapes the shared DiT in DAgger and is dropped at execution.}
\label{fig:arch}
\end{figure}

\begin{figure*}[t]
\centering
\includegraphics[width=\textwidth,trim=0 2pt 0 10pt,clip]{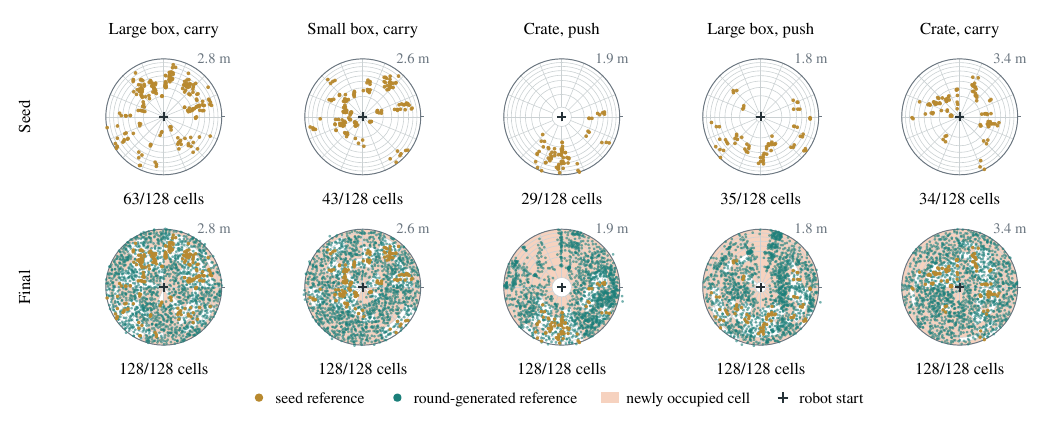}
\caption{Reference endpoints on the 128-cell polar grid for seed
$\mathcal{B}_0$ (top, 651 refs) and final $\mathcal{B}_3$ (bottom, 8,211 refs).
Each dot plots a trajectory's achieved object endpoint relative to the centered
initial robot pose; shaded cells were empty in $\mathcal{B}_0$.}
\label{fig:coverage}
\end{figure*}

\textbf{Exploration policy.}
Data efficiency hinges on $\pi_E(a\mid o_E)$ generalizing to sparse goals
(raising $p_k(c\mid g)$ in Eq.~\eqref{eq:cell-disc}). We compare three
${\approx}19.5$M explorers: (i) a deterministic \emph{MLP}; (ii)
\emph{action-only diffusion}~\citep{chi2023diffusion}; and (iii) a diffusion
\emph{world--action model (WAM)} with auxiliary future-state prediction during
training, learning dynamics-aware representations while keeping an action-only
execution interface (Sec.~\ref{sec:exp-ablation}).

\textbf{Architecture and training.}
$\pi_M$ is a $[1024,1024,512]$ MLP actor--critic outputting 29-D joint targets,
trained on $\mathcal{B}_{k+1}$ with distributed PPO (horizon 32, minibatch
16,384, lr $2\times 10^{-5}$). For $\pi_E$ (WAM, ${\approx}19.5$M,
Fig.~\ref{fig:arch}), a 2-layer transformer ($d{=}384$, 8 heads) embeds $o_E$
to condition a 5-layer shared DiT with an \emph{action mode} (29-D $a_t$) and
auxiliary \emph{state mode} (next 30 frames of relative joint, object, and base
motion). Masked self-attention blocks action tokens from state tokens, so the
state branch drops at execution (4 DDIM steps). Online DAgger decouples both
targets in one rollout: frozen $\pi_M$ labels $a_t$ while the simulator steps
$\pi_E$'s action for the 30-frame future state, avoiding branched
rollouts~\citep{ye2026predactor}. Both modes use equally weighted denoising
losses.

\subsection{Real-World Deployment}\label{sec:method-deploy}
For onboard 50\,Hz execution and smooth inter-task handoff on Unitree G1, we
distill $\mathcal{B}_3$ and $\pi_M^3$ into a lightweight destination-only
policy $\pi_{\mathrm{deploy}}$ atop a frozen whole-body decoder
(SONIC~\citep{luo2025sonic}). A task-conditioned transformer maps $o_E$ to two
32-D FSQ latents decoded into 29 joint targets. Using \emph{progressive
reference masking}, it learns full interactions from $g$ alone, then refines
under domain-randomized distillation and PPO on mixed goal-only and reference
episodes.

\section{Experiments}\label{sec:experiments}

We evaluate Emelia on five locomanipulation tasks: carrying a large box, small
box, and crate, and pushing a large box and crate. Starting from ULTRA's
open-source seed library $\mathcal{B}_0$ (651 clips)~\citep{he2026ultra} and
our initial WAM explorer $\pi_E^0$ on $\mathcal{B}_0$, three Emelia rounds in Isaac Gym (${\approx}50$ RTX-4090 GPU-hours)
expand the library to 8,211 clips while tightening process checks
($Q_1 \to Q_2 \to Q_3$). We evaluate in-distribution (ID) success on the 651
seed goals and out-of-distribution (OOD) generalization on randomly sampled
unseen goals across the full 128-cell annulus (4,096 random-goal episodes
per task).

\subsection{Can Emelia Expand Sparse Seeds to Omnidirectional Coverage?}\label{sec:exp-main}
A central question is whether self-generated rollouts can break out of the seed
distribution without eroding existing skills. As shown in
Fig.~\ref{fig:coverage} and Table~\ref{tab:main}, three rounds fill every empty
cell across all five tasks and steadily lift mean random-goal OOD success from
52.85\% to 77.93\% (71.49\% and 77.10\% in Rounds 1--2), while preserving
mean ID accuracy. Crucially, the largest gains appear where seeds are
sparsest rather than near existing demonstrations. On crate pushing---the sparsest task in
$\mathcal{B}_0$ (29/128 cells, zero behind-the-robot seeds in
Fig.~\ref{fig:coverage})---Emelia fills all 128 cells and more than doubles OOD
success from 28.88\% to 71.46\% (+42.6\,pp) while also lifting ID accuracy
(Table~\ref{tab:main}). Large-box pushing and crate carrying show the same
trend, each gaining over +24\,pp on unseen omnidirectional goals.

\begin{table}[t]
\centering\footnotesize
\renewcommand{\arraystretch}{0.88}
\setlength{\tabcolsep}{2.8pt}
\caption{Seed vs.\ final (3-round) results on five primary tasks (OOD: 4,096
random goals/task; higher OOD/ID in \textbf{bold}).}
\label{tab:main}
\begin{tabular}{lrrrrrr}
\toprule
& \multicolumn{2}{c}{Cells (/128)} & \multicolumn{2}{c}{OOD (\%)} & \multicolumn{2}{c}{ID (\%)}\\
\cmidrule(lr){2-3}\cmidrule(lr){4-5}\cmidrule(lr){6-7}
Task & Seed & Final & Seed & Final & Seed & Final\\
\midrule
Large box, carry & 63 & \textbf{128} & 73.05 & \textbf{88.96} & 89.14 & \textbf{92.31}\\
Small box, carry & 43 & \textbf{128} & 66.31 & \textbf{82.13} & \textbf{93.21} & 92.11\\
Crate, push      & 29 & \textbf{128} & 28.88 & \textbf{71.46} & 84.62 & \textbf{87.99}\\
Large box, push  & 35 & \textbf{128} & 49.54 & \textbf{74.29} & \textbf{76.88} & 75.15\\
Crate, carry     & 34 & \textbf{128} & 46.46 & \textbf{72.83} & 85.77 & \textbf{91.14}\\
\midrule
Mean & 40.8 & \textbf{128.0} & 52.85 & \textbf{77.93} & 85.92 & \textbf{87.74}\\
\bottomrule
\end{tabular}
\end{table}

\begin{figure}[b]
\centering
\includegraphics[width=0.98\linewidth]{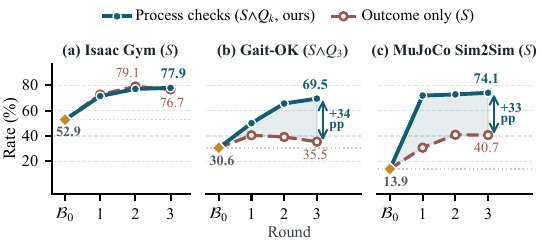}
\caption{Direct $\pi_E^k$ evaluation (5-task random-goal mean): (a) Isaac Gym
($S$), (b) gait-qualified ($S\wedge Q_3$), (c) zero-shot MuJoCo ($S$).}
\label{fig:gait}
\end{figure}

\begin{figure*}[t]
\centering
\includegraphics[width=\textwidth]{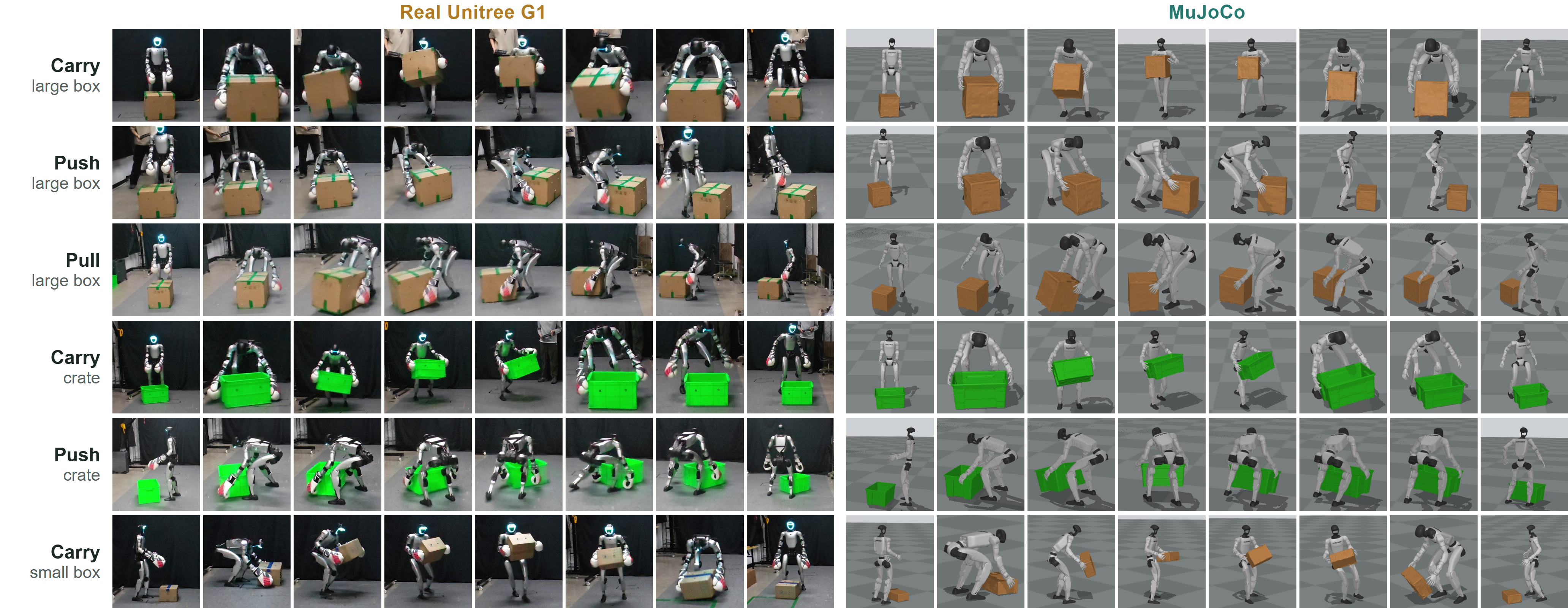}
\caption{Physical Unitree G1 (left) and MuJoCo sim-to-sim (right) at matching
phases across all six hardware tasks (eight phases each): large-box
carry/push/pull, crate carry/push, and small-box carry. Real and simulated
postures closely match.}
\label{fig:real}
\end{figure*}

\subsection{Why Are Process Checks Necessary for Data Quality and Transfer?}\label{sec:exp-checks}
Comparing Emelia with an outcome-only loop ($S$-only) exposes a sharp gap
between training accuracy and physical quality (Fig.~\ref{fig:gait}). Both fill
all 128 cells with similar training-sim OOD success (77.9\% vs.\ 76.7\%,
Fig.~\ref{fig:gait}a). Under $S$-only, however, shuffling gaits accumulate,
peaking at 40.5\% in Round~1 then falling to 35.5\% by Round~3
(Fig.~\ref{fig:gait}b). Tightened process checks (calibrated offline on 40--120
human labels/round, 86--93\% agreement) preserve discovery while lifting
gait-qualified success to 69.5\%. Crucially, this governs transfer: zero-shot
in MuJoCo, $S$-only stalls at 40.7\% whereas Emelia reaches 74.1\% from 13.9\%
(Fig.~\ref{fig:gait}c). Sustained growth requires shaping \emph{how} the loop
expands, not just how fast.

\subsection{Key Ablations}\label{sec:exp-ablation}
\textbf{Why not imitate successful rollouts directly?}
Table~\ref{tab:ablation} (top) tests Conditions~(2)--(3)
(Sec.~\ref{sec:method-growth}). Under identical budgets, direct BC on recorded
successes (like filtered GCSL~\citep{ghosh2021gcsl}) barely improves over the
seed because open-loop clips lack corrective labels under drift. Turning each
success into a closed-loop PPO tracking target before DAgger breaks this
bottleneck (+13.8\,pp over Direct BC), keeping $M_k > 97.9\%$ and
$R_k = 92\text{--}94\%$ across rounds.

\textbf{How should $\pi_E$ be parameterized to maximize OOD exploration?}
Table~\ref{tab:ablation} (bottom) tests Condition~(1)---raising $p_k(c\mid g)$
in Eq.~\eqref{eq:cell-disc}---on the same $\mathcal{B}_0$ and frozen $\pi_M$.
Diffusion WAM beats equal-size MLP and action-only Diffusion
Policy~\citep{chi2023diffusion} on unseen random goals, doubling qualified
yield over MLP and outperforming action-only by +14.2\,pp. Predicting
30-frame dynamics forces the backbone to learn contact physics over local
mappings, boosting OOD discovery.

\begin{table}[t]
\centering\footnotesize
\renewcommand{\arraystretch}{0.86}
\setlength{\tabcolsep}{2.8pt}
\caption{Key ablations: mastery (Round 1, 4,096 random goals/task) and
${\approx}19.5$M explorers on $\mathcal{B}_0$ (64k updates, 20,480 tries).}
\label{tab:ablation}
\begin{tabular}{lrrr}
\toprule
Variant & OOD (\%) & Yield ($S{\wedge}Q$) & New Cells\\
\midrule
\multicolumn{4}{l}{\textit{Closed-loop mastery (Round 1, vs.\ Seed 52.85\%)}}\\
Direct BC (recorded actions) & 57.67 & -- & --\\
\textbf{PPO Mastery + DAgger (ours)} & \textbf{71.49} & -- & --\\
\midrule
\multicolumn{4}{l}{\textit{Explorer architecture ($\mathcal{B}_0$, ${\approx}19.5$M, 20,480 attempts)}}\\
MLP & 25.72 & 3,583 (1.00$\times$) & +287\\
Action-only Diffusion & 38.66 & 5,212 (1.45$\times$) & +336\\
\textbf{Diffusion WAM (ours)} & \textbf{52.85} & \textbf{7,378 (2.06$\times$)} & \textbf{+373}\\
\bottomrule
\end{tabular}
\end{table}

\subsection{Does the Expanded Library Enable High-Quality Omnidirectional Deployment?}\label{sec:exp-real}
To isolate library expansion from the frozen SONIC decoder, we compare the
same deployer trained on $\mathcal{B}_0$ vs.\ $\mathcal{B}_3$ across 640 paired
random-goal 360$^\circ$ MuJoCo trials (Fig.~\ref{fig:sonic}). The
$\mathcal{B}_0$ policy falls often and is unsafe for hardware, whereas
$\mathcal{B}_3$ cuts falls 24$\times$ and raises gait-qualified success over
tenfold. Deployed zero-shot sim-to-real at 50\,Hz with mocap on Unitree G1
across 128 random-goal trials in four directions on six tasks (five primary
plus Emelia-expanded pulling; Fig.~\ref{fig:real}, Table~\ref{tab:real}), it
achieves \textbf{95.3\%} success with \textbf{zero falls}, 0.09\,m placement
error, and 10/12 continuous multi-goal cycles, with matching real--sim postures.

\begin{table}[t]
\centering\footnotesize
\begin{minipage}[t]{0.48\linewidth}
\vspace{0pt}
\centering
\captionof{table}{Unitree G1 hardware results (128 trials).}
\label{tab:real}
\renewcommand{\arraystretch}{0.86}
\setlength{\tabcolsep}{1.8pt}
\begin{tabular}{lrr}
\toprule
Task & N & Success\\
\midrule
L-box, carry & 54 & 54 (100\%)\\
S-box, carry & 20 & 20 (100\%)\\
L-box, push  & 12 & 10 (83\%)\\
L-box, pull  & 10 & 8 (80\%)\\
Crate, carry & 20 & 18 (90\%)\\
Crate, push  & 12 & 12 (100\%)\\
\midrule
All (0 falls) & 128 & \textbf{122 (95.3\%)}\\
\bottomrule
\end{tabular}
\end{minipage}\hfill
\begin{minipage}[t]{0.49\linewidth}
\vspace{0pt}
\centering
\includegraphics[width=0.95\linewidth]{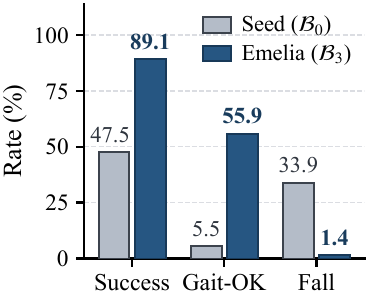}
\captionof{figure}{Same deployer on $\mathcal{B}_0$ vs.\ $\mathcal{B}_3$ (640 paired 360$^\circ$ MuJoCo trials).}
\label{fig:sonic}
\end{minipage}
\end{table}

\section{Conclusion and Future Work}\label{sec:conclusion}
We presented Emelia, an exploration--mastery--distillation loop jointly
building a destination-only policy and executable reference library. Sustained
growth relies on all three stages, with process checks preserving gaits and WAM
accelerating exploration (122/128 on G1, zero falls).

Reference scarcity is a key bottleneck for destination-only humanoid
locomanipulation. Ongoing work extends this evaluation to (i) finer-grained
loop ablations on iterative explorer updates and multi-task sharing, (ii)
decoupled planning-and-control baselines, and (iii) the broader simulated
skills in Fig.~\ref{fig:teaser} (kicking, pick-up, sitting, and suitcase
pulling). We will release the expanded executable library upon acceptance to
support humanoid control research.

\bibliographystyle{plainnat}
\bibliography{references}

@inproceedings{dao2024box,
  title = {{Sim-to-Real Learning for Humanoid Box Loco-Manipulation}},
  author = {Jeremy Dao and others},
  year = {2024},
  booktitle = {IEEE International Conference on Robotics and Automation}
}

@article{xie2023boxplanning,
  title = {{Hierarchical Planning and Control for Box Loco-Manipulation}},
  author = {Zhaoming Xie and others},
  year = {2023},
  journal = {Proceedings of the ACM on Computer Graphics and Interactive Techniques}
}

@inproceedings{he2026ultra,
  title = {{ULTRA: Unified Multimodal Control for Autonomous Humanoid Whole-Body Loco-Manipulation}},
  author = {Xialin He and others},
  year = {2026},
  booktitle = {IEEE/RSJ International Conference on Intelligent Robots and Systems}
}

@article{hwang2026dcrr,
  title = {{Learning Distance-Conditioned Object Transport for Humanoid Loco-Manipulation from a Single Motion Clip}},
  author = {Yuhyeon Hwang and others},
  year = {2026},
  journal = {arXiv:2609.21467}
}

@inproceedings{tessler2025maskedmanipulator,
  title = {{MaskedManipulator: Versatile Whole-Body Manipulation}},
  author = {Tessler, Chen and others},
  year = {2025},
  booktitle = {ACM SIGGRAPH Conference and Exhibition on Computer Graphics and Interactive Techniques in Asia}
}

@inproceedings{ciebielski2025tamp,
  title = {{Task and Motion Planning for Humanoid Loco-Manipulation}},
  author = {Michal Ciebielski and others},
  year = {2025},
  booktitle = {IEEE-RAS International Conference on Humanoid Robots}
}

@inproceedings{cao2026hiwet,
  title = {{HiWET: Hierarchical World-Frame End-Effector Tracking for Long-Horizon Humanoid Loco-Manipulation}},
  author = {Zhanxiang Cao and others},
  year = {2026},
  booktitle = {Robotics: Science and Systems}
}

@inproceedings{wang2026references,
  title = {{Generalizing from References using a Multi-Task Reference and Goal-Driven RL Framework}},
  author = {Jiashun Wang and others},
  year = {2026},
  booktitle = {Robotics: Science and Systems}
}

@article{lin2026humanoidmimicgen,
  title = {{HumanoidMimicGen: Data Generation for Loco-Manipulation via Whole-Body Planning}},
  author = {Lin, Kevin and others},
  year = {2026},
  journal = {arXiv:2605.27724}
}

@article{taouil2026motiondisco,
  title = {{MotionDisco: Motion Discovery for Extreme Humanoid Loco-Manipulation}},
  author = {Taouil, Ilyass and others},
  year = {2026},
  journal = {arXiv:2606.06139}
}

@article{xie2026grail,
  title = {{GRAIL: Generating Humanoid Loco-Manipulation from World Models}},
  author = {Tianyi Xie and others},
  year = {2026},
  journal = {arXiv:2606.05160}
}

@inproceedings{yang2026omniretarget,
  title = {{OmniRetarget: Interaction-Preserving Data Generation for Humanoid Whole-Body Loco-Manipulation and Scene Interaction}},
  author = {Yang, Lujie and others},
  year = {2026},
  booktitle = {IEEE International Conference on Robotics and Automation}
}

@article{li2023omomo,
  title = {{Object Motion Guided Human Motion Synthesis}},
  author = {Jiaman Li and others},
  year = {2023},
  journal = {ACM Transactions on Graphics}
}

@inproceedings{mandlekar2023mimicgen,
  title = {{MimicGen: A Data Generation System for Scalable Robot Learning using Human Demonstrations}},
  author = {Ajay Mandlekar and others},
  year = {2023},
  booktitle = {Conference on Robot Learning}
}

@inproceedings{yang2025physicsgen,
  title = {{Physics-Driven Data Generation for Contact-Rich Manipulation via Trajectory Optimization}},
  author = {Lujie Yang and others},
  year = {2025},
  booktitle = {Robotics: Science and Systems}
}

@inproceedings{xu2025intermimic,
  title = {{InterMimic: Towards Universal Whole-Body Control for Physics-Based Human-Object Interactions}},
  author = {Xu, Sirui and others},
  year = {2025},
  booktitle = {IEEE/CVF Conference on Computer Vision and Pattern Recognition}
}

@article{ecoffet2021return,
  title = {{First Return, Then Explore}},
  author = {Adrien Ecoffet and others},
  year = {2021},
  journal = {Nature}
}

@inproceedings{oh2018sil,
  title = {{Self-Imitation Learning}},
  author = {Junhyuk Oh and others},
  year = {2018},
  booktitle = {International Conference on Machine Learning}
}

@inproceedings{ghosh2021gcsl,
  title = {{Learning to Reach Goals via Iterated Supervised Learning}},
  author = {Dibya Ghosh and others},
  year = {2021},
  booktitle = {International Conference on Learning Representations}
}

@inproceedings{andrychowicz2017her,
  title = {{Hindsight Experience Replay}},
  author = {Andrychowicz, Marcin and others},
  year = {2017},
  booktitle = {Advances in Neural Information Processing Systems}
}

@article{ye2026predactor,
  title = {{PredActor: Predictive Action Diffusion for Steerable Onboard Humanoid Control}},
  author = {Lei Ye and others},
  year = {2026},
  journal = {arXiv:2609.24840}
}

@inproceedings{huang2026diffusionmpc,
  title = {{Flexible Locomotion Learning with Diffusion Model Predictive Control}},
  author = {Runhan Huang and others},
  year = {2026},
  booktitle = {IEEE International Conference on Robotics and Automation}
}

@inproceedings{chi2023diffusion,
  title = {{Diffusion Policy: Visuomotor Policy Learning via Action Diffusion}},
  author = {Cheng Chi and others},
  year = {2023},
  booktitle = {Robotics: Science and Systems}
}

@inproceedings{xie2025ldp,
  title = {{Latent Diffusion Planning for Imitation Learning}},
  author = {Amber Xie and others},
  year = {2025},
  booktitle = {International Conference on Machine Learning}
}

@inproceedings{janner2022diffuser,
  title = {{Planning with Diffusion for Flexible Behavior Synthesis}},
  author = {Janner, Michael and others},
  year = {2022},
  booktitle = {International Conference on Machine Learning}
}

@article{liao2025beyondmimic,
  title = {{BeyondMimic: From Motion Tracking to Versatile Humanoid Control via Guided Diffusion}},
  author = {Liao, Qiayuan and others},
  year = {2025},
  journal = {arXiv:2508.08241}
}

@inproceedings{huang2025diffuseloco,
  title = {{DiffuseLoco: Real-Time Legged Locomotion Control with Diffusion from Offline Datasets}},
  author = {Huang, Xiaoyu and others},
  year = {2024},
  booktitle = {Conference on Robot Learning}
}

@inproceedings{ross2011dagger,
  title = {{A Reduction of Imitation Learning and Structured Prediction to No-Regret Online Learning}},
  author = {St{\'e}phane Ross and others},
  year = {2011},
  booktitle = {International Conference on Artificial Intelligence and Statistics}
}

@article{peng2018deepmimic,
  title = {{DeepMimic: Example-Guided Deep Reinforcement Learning of Physics-Based Character Skills}},
  author = {Xue Bin Peng and others},
  year = {2018},
  journal = {ACM Transactions on Graphics}
}

@article{schulman2017ppo,
  title = {{Proximal Policy Optimization Algorithms}},
  author = {John Schulman and others},
  year = {2017},
  journal = {arXiv:1707.06347}
}

@inproceedings{singh2026expert,
  title = {{Expert-Guided Imitation for Learning Humanoid Loco-Manipulation from Motion Capture}},
  author = {Rohan P. Singh and others},
  year = {2026},
  booktitle = {IEEE/SICE International Symposium on System Integration}
}

@inproceedings{hu2026vofa,
  title = {{VOFA: Visual Object-Goal Pushing with Force-Adaptive Control for Humanoids}},
  author = {Zichao Hu and others},
  year = {2026},
  booktitle = {IEEE/RSJ International Conference on Intelligent Robots and Systems}
}

@inproceedings{ben2025homie,
  title = {{HOMIE: Humanoid Loco-Manipulation with Isomorphic Exoskeleton Cockpit}},
  author = {Qingwei Ben and others},
  year = {2025},
  booktitle = {Robotics: Science and Systems}
}

@inproceedings{he2024omnih2o,
  title = {{OmniH2O: Universal and Dexterous Human-to-Humanoid Whole-Body Teleoperation and Learning}},
  author = {He, Tairan and others},
  year = {2024},
  booktitle = {Conference on Robot Learning}
}

@inproceedings{he2025asap,
  title = {{ASAP: Aligning Simulation and Real-World Physics for Learning Agile Humanoid Whole-Body Skills}},
  author = {Tairan He and others},
  year = {2025},
  booktitle = {Robotics: Science and Systems}
}

@article{luo2025sonic,
  title = {{SONIC: Supersizing Motion Tracking for Natural Humanoid Whole-Body Control}},
  author = {Luo, Zhengyi and others},
  year = {2025},
  journal = {arXiv:2511.07820}
}

@article{chen2025gmt,
  title = {{GMT: General Motion Tracking for Humanoid Whole-Body Control}},
  author = {Chen, Zixuan and others},
  year = {2025},
  journal = {arXiv:2506.14770}
}
\end{document}